\documentclass[10pt,twocolumn,letterpaper]{article}
\usepackage[T1]{fontenc}
\usepackage[pagenumbers]{cvpr}

\usepackage{array}
\newcommand{\edtbench}{EDT-Bench}
\newcommand{\edt}{EDT}
\newcommand{\wrap}{\operatorname{wrap}}
\newcommand{\pending}{\textemdash}

\definecolor{cvprblue}{rgb}{0.21,0.49,0.74}
\usepackage[breaklinks,colorlinks,allcolors=cvprblue]{hyperref}
\title{Embodied Drone Tracking in the Wild: Benchmark and Baseline}
\author{%
  Jingyu Zhang\textsuperscript{1}, Dongdong Li\textsuperscript{1},
  Yangliu Kuai\textsuperscript{1}, Yan Fan\textsuperscript{1},
  Pengfei Zhu\textsuperscript{2}\\[3pt]
  \textsuperscript{1}National University of Defense Technology
  \quad \textsuperscript{2}Southeast University
}
\hypersetup{%
  pdftitle={Embodied Drone Tracking in the Wild: Benchmark and Baseline},
  pdfauthor={Jingyu Zhang, Dongdong Li, Yangliu Kuai, Yan Fan, Pengfei Zhu},
  pdfdisplaydoctitle=true
}
\makeatletter
\ifdefined\pdftexversion
  \patchcmd{\Gread@pdf}{\Gread@transgrouptrue}{\Gread@transgroupfalse}{}{}
\fi
\apptocmd{\@maketitle}{\begin{minipage}{\textwidth}
\centering
\includegraphics[width=\linewidth]{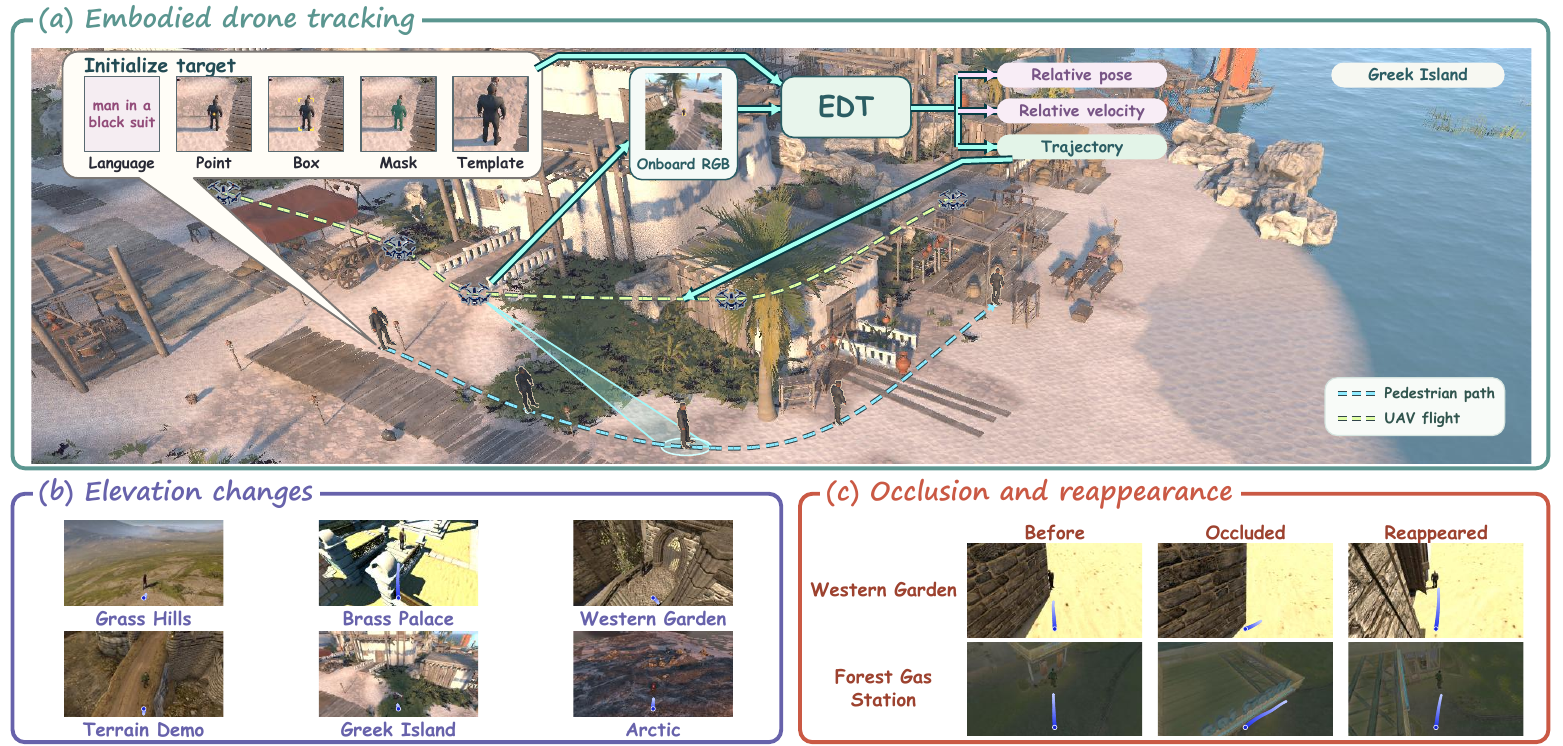}
\captionof{figure}{The Embodied Drone Tracking Benchmark (EDT-Bench) links target prompts to flight control. (a) Five prompts identify the same target in the first view. The embodied drone tracking baseline (EDT) uses a later view to predict the illustrated flight segment. (b) Large elevation changes in six UnrealZoo scenes. (c) Two sequences show the target before, during, and after occlusion. Blue overlays show two seconds of recorded expert motion, aligned with camera yaw and scaled for display.}
\label{fig:teaser}
\end{minipage}
}{}{\PackageError{EDT}{Could not insert teaser}{}}
\makeatother
\begin{document}
\maketitle
\begin{abstract}
Embodied drone tracking requires a drone agent to follow a moving target while actively controlling its viewpoint and avoiding obstacles. Drones offer broad views and flexible altitude adjustment, yet target motion and interrupted visibility make this perception-control coupling challenging. Existing benchmarks provide limited coverage of substantial target elevation changes and complex occlusions. We introduce the Embodied Drone Tracking Benchmark (EDT-Bench), built on UnrealZoo to address this gap. It supports language, point, bounding box, mask, and template initialization across diverse environments. Across 96 scenes, EDT-Bench contains 4,496 expert--perturbed pairs and 1,024 test reference flights, totaling 10,016 trajectories and 2,078,438 frames. We further propose EDT, a baseline built on frozen SAM2 representations. Its action head uses spatial features and compressed memory to predict waypoints, supervised by relative pose and velocity. A unified closed-loop protocol tests robustness at varying difficulty, including long occlusions, and generalization across scenes and target categories. In the matched box-prompt comparison, EDT outperforms the baselines on all four metrics, reaching 67.68\% success. Together, EDT-Bench and EDT offer training and evaluation resources alongside a reference baseline for multi-prompt embodied drone tracking under diverse targets and complex scenarios.
\end{abstract}

\section{Introduction}
\label{sec:intro}
In embodied drone tracking, an unmanned aerial vehicle (UAV) follows a moving target using its onboard camera. Applications include search and rescue, field observation, and filming. Conventional visual tracking takes a recorded video as input. In embodied tracking, the policy also controls the camera's movement, so each flight command changes the next observation.

Aerial tracking benchmarks specify targets in different ways. UAV-Track VLA is a vision-language-action (VLA) tracker that uses language prompts~\citep{zhang2026uavtrackvla}. A description may be ambiguous when several targets look alike or appear small from the air. A reference image or a bounding box provides more direct visual information~\citep{sun2026oavat,ravi2024sam2}. Performance across benchmarks can therefore reflect differences in what the policy knows at the start. A common benchmark should let different prompts identify the same target under the same flight conditions.

Terrain and obstacles pose another challenge. UAV-Track VLA uses urban roads, and the Drone Active Tracking (DAT) benchmark changes weather and lighting across scenes such as streets, villages, and open areas~\citep{zhang2026uavtrackvla,sun2024dat}. DeTrack includes several types of occlusion in urban scenes~\citep{hu2026detrack}. Large elevation changes and blocked views call for different flight adjustments. When a target climbs stairs or a slope, the drone may need to change height to keep it in view. When a building blocks the target, the drone may need to move around it to recover the view safely (Fig.~\ref{fig:teaser}).

\edtbench{} brings these challenges together in UnrealZoo~\citep{zhong2025unrealzoo}. Its scenes span indoor spaces, built-up areas, and natural terrain. Targets include pedestrians, robot dogs, cars, motorcycles, and animals. Each test episode provides five prompts for the same target. The benchmark fixes target and distractor routes and uses a common flight interface, so policies can be compared along the same routes. An expert collects training flights that respond to elevation changes, avoid obstacles, and recover from occlusion. We also record perturbed views to train the policy to recover from flight errors.

We design \edt{} to test whether a compact action model can make use of these prompts and track through occlusion. Large VLA models can interpret flexible instructions, but UAV-Track VLA and CosFly-VLA use only a few recent frames at each step~\citep{zhang2026uavtrackvla,ren2026cosflyvla}. During a long occlusion, a short window may lose the last clear view of the target. EDT uses Segment Anything Model 2 (SAM2) to identify the target from spatial prompts and follow its mask through the video. A separate action model reads a longer history of compressed features. Language grounding runs only at initialization, avoiding a language-model pass at each flight step.

Our contributions are threefold.
\begin{itemize}
  \item We build \edtbench{}, a photorealistic dataset with diverse scenes and targets, and expert demonstrations of obstacle avoidance and occlusion recovery.
  \item We define a fixed-route protocol with five prompts and four tasks: single-target tracking (STT), distractor tracking (DT), occlusion tracking (OT), and unseen target tracking (UTT).
  \item We develop \edt{}, which predicts waypoints using visual history and auxiliary supervision on relative pose and velocity. It leads all four overall metrics in the matched box-prompt comparison.
\end{itemize}

\section{Related work}
\paragraph{Embodied visual tracking.}
Early active trackers learn camera control from visual observations through reinforcement learning~\citep{luo2018active,zhong2019advat}. Embodied Visual Tracking (EVT) uses masks from language prompts and offline reinforcement learning to train a recurrent policy~\citep{zhong2024evt}. TrackVLA learns target recognition and trajectory prediction together~\citep{wang2025trackvla}. TrackVLA++ adds spatial reasoning and target memory to handle occlusion and distractors~\citep{liu2025trackvlapp}.

\paragraph{Embodied drone tracking.}
UAV123 and VisDrone evaluate tracking in recorded RGB video~\citep{mueller2016uav123,zhu2022visdrone}. VTUAV pairs visible and thermal frames~\citep{zhang2022vtuav}, while WebUAV-3M supplies language and audio descriptions~\citep{zhang2023webuav}. In closed-loop tracking, D-VAT learns to control a micro aerial vehicle from monocular images, and DAT evaluates a range of scenes and weather conditions in Webots~\citep{dionigi2024dvat,sun2024dat}. DeTrack tests several types of occlusion and uses separate world models to predict visual features at high and low flight altitudes~\citep{hu2026detrack}. UAV-Track VLA adapts the pretrained $\pi_{0.5}$ model for aerial tracking using frame compression and target position supervision~\citep{zhang2026uavtrackvla}. CosFly-Track generates tracking data by optimizing trajectories for visibility, motion limits, and obstacle clearance~\citep{wang2026cosflytrack}. CosFly-VLA combines pretraining for spatial reasoning, supervised learning, and closed-loop reinforcement learning to handle long occlusions~\citep{ren2026cosflyvla}.

\paragraph{Target specification.}
Many tracking policies start from a language description~\citep{zhong2024evt,wang2025trackvla,zhang2026uavtrackvla}. SAMWISE adds language conditioning to SAM2 for streaming video segmentation~\citep{cuttano2025samwise}. A point, box, or mask can identify one target when several share the same description. Unified Spatial-Semantic (USS) prompts combine these options with language for ground tracking~\citep{xie2026uss}. Follow Anything (FAn) links target localization to visual control, while Occlusion-Aware Visual Active Tracking (OA-VAT) initializes from a reference image and plans routes for occlusion recovery~\citep{maalouf2024followanything,sun2026oavat}.

\section{EDT-Bench}
\label{sec:benchmark}
\begin{figure*}[t]
 \centering
 \includegraphics[width=\textwidth]{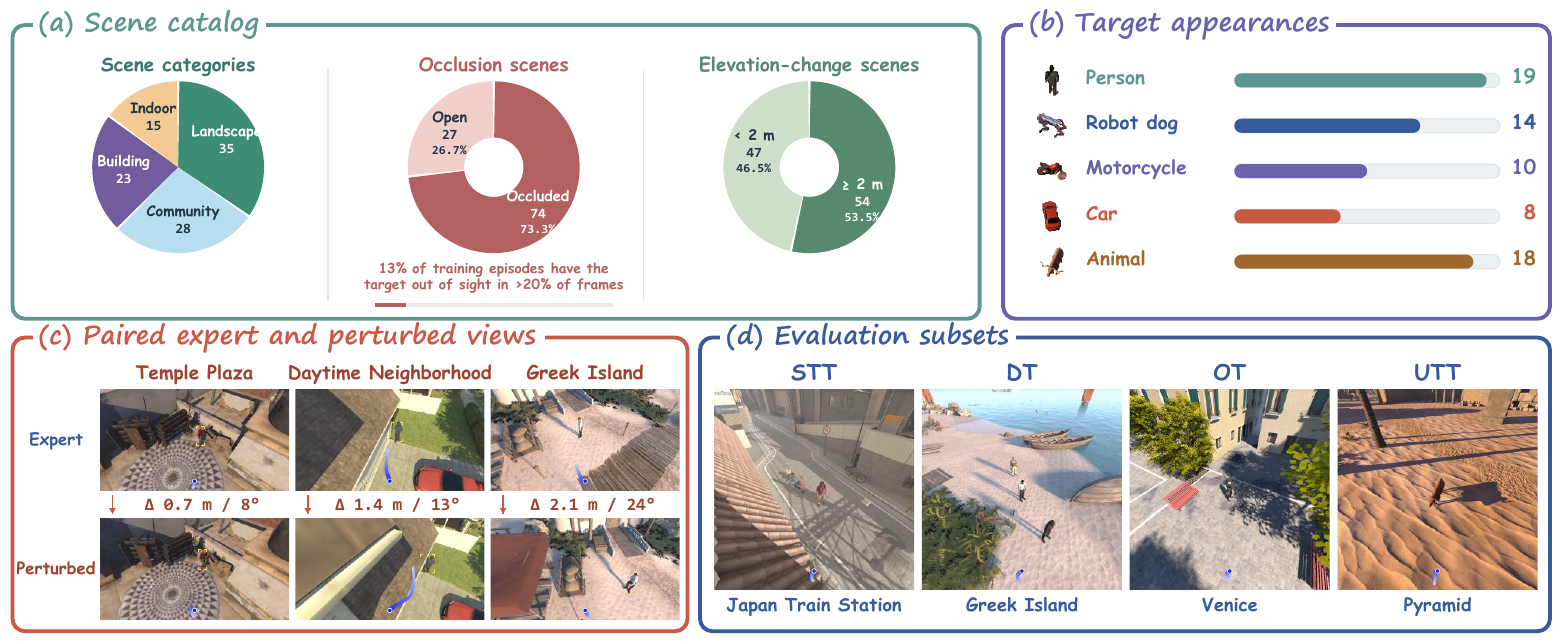}
 \caption{EDT-Bench examples and coverage. (a) Scene types~\citep{zhong2025unrealzoo}, building occlusion, and elevation changes in the 101-scene UnrealZoo inventory. In 13\% of training episodes (1,052 of 8,102), the target is out of sight in more than 20\% of frames, measured by the absence of a target mask. (b) Target appearances. (c) Paired expert and perturbed views. (d) The four tasks. Blue overlays show two seconds of recorded motion in (c) and predicted motion in (d), aligned with camera yaw.}
 \label{fig:dataset}
\end{figure*}

\subsection{Task definition}
A single prompt specifies which target to follow in the first frame. It can be a language description, a point, a box, a mask, or a reference image. At each step, the policy uses the prompt and camera observations to predict a sequence of flight waypoints:
\begin{equation}
 \widehat W_t = \pi_\theta(I_{0:t},\rho)
             = (\widehat w_{t,1},\ldots,\widehat w_{t,K}).
 \label{eq:task}
\end{equation}
Here, $\pi_\theta$ is the policy with parameters $\theta$, $\rho$ is the initial prompt, and $I_{0:t}$ is the sequence of red, green, and blue (RGB) images from the first frame $I_0$ to the current frame $I_t$. The prediction $\widehat W_t$ contains $K$ waypoints. Its $k$-th waypoint is
\begin{equation}
 \widehat w_{t,k} = (\Delta\widehat x_{t,k},\,\Delta\widehat y_{t,k},
                      \,\Delta\widehat z_{t,k},\,\Delta\widehat\psi_{t,k}).
 \label{eq:waypoint-components}
\end{equation}
The first three terms are forward, lateral, and vertical offsets in the drone's yaw frame at step $t$. The last is the yaw change. EDT predicts $K=10$ waypoints spaced $0.2$\,s apart, executes the first waypoint, and replans from the next image. The same flight interface maps other policy outputs, such as discrete actions, to translational velocity and yaw commands.

\subsection{Data collection}
\paragraph{Expert demonstrations.}
The expert plans recovery paths when an obstacle blocks the target and checks for obstacles before moving. It uses simulator state to set a desired horizontal distance and height relative to the target. These offsets depend on the target type and scene. A faster or larger vehicle usually needs more space than a pedestrian or a robot dog. The desired height changes as the target goes up or down. Depth probes along the planned path let the expert adjust its motion before it reaches an obstacle.

If an obstacle blocks the target, the expert checks candidate views to either side and at different heights. It resumes following when it finds a clear view. These flights show how a change in direction or height can bring the target back into view. At test time, the policy receives only the initial prompt and subsequent camera images.

\paragraph{Training perturbations.}
Small flight errors can move the camera to views missing from expert demonstrations~\citep{ross2011dagger,laskey2017dart}. To teach the policy to recover from such errors, we change the drone's pose while keeping the target motion fixed. Each segment lasts 12--16 frames at $0.2$\,s per frame. We sample one of three strengths and independently choose whether to change position and yaw. The offset rises from zero and returns smoothly to zero under $\sin^2(\pi\tau)$, where $\tau\in[0,1]$ is the fraction of the segment elapsed. Position offsets vary in horizontal direction and height. Their size scales with the following distance up to a cap.

The training labels show how to fly from the new view back toward the expert route. We express the expert's future poses in the drone's current yaw frame:
\begin{equation}
 w_{t,k}=[R_t(x_{t+k}^{E}-x_t),\
          \wrap(\psi_{t+k}^{E}-\psi_t)].
 \label{eq:wp}
\end{equation}
Here, $(x_t,\psi_t)$ is the current position and yaw, $(x_{t+k}^{E},\psi_{t+k}^{E})$ is the expert pose $k$ steps ahead, and $R_t=R_z(-\psi_t)$ rotates world coordinates into the current yaw frame. The function $\wrap$ keeps angle differences in the principal range. Both views in a pair stay in the same split.

\subsection{Dataset statistics}
\begin{table*}[t]
\centering
\caption{Aerial tracking benchmarks. EDT-Bench reports the union of demonstration and test scenes. Its frame and trajectory totals include paired demonstrations and test reference flights. DeTrack counts target routes. Dashes indicate unreported counts.}
\label{tab:benchmarks}
\small
\setlength{\tabcolsep}{3.5pt}
\begin{tabular*}{\textwidth}{@{\extracolsep{\fill}}>{\raggedright\arraybackslash}p{.145\textwidth}>{\raggedright\arraybackslash}p{.13\textwidth}>{\raggedright\arraybackslash}p{.15\textwidth}ccc>{\raggedright\arraybackslash}p{.215\textwidth}@{}}
\toprule
Benchmark & Simulator & Initial prompt & \shortstack{Scene\\coverage} & Frames & Trajectories & Target categories \\
\midrule
DAT~\citep{sun2024dat} & Webots & Scene-defined & 6 layouts & \pending & \pending & Cars, motorcycles, people, wheeled and legged robots \\
DeTrack~\citep{hu2026detrack} & Unreal Engine, AirSim & Scene-defined & 4 maps & \pending & 11,368 & People, vehicles, bicycles \\
\mbox{UAV-Track}~\citep{zhang2026uavtrackvla} & CARLA & Language & 8 maps & 892,756 & \pending & Pedestrians, motor vehicles, two-wheelers (bicycles and motorcycles) \\
\mbox{CosFly-Track}~\citep{wang2026cosflytrack} & CARLA & Language & 16 maps & 2.4M & 12K & Pedestrians \\
\midrule
EDT-Bench & UnrealZoo & Language, point, box, mask, template & 96 scenes & 2,078,438 & 10,016 & People, robot dogs, motorcycles, cars, animals \\
\bottomrule
\end{tabular*}
\end{table*}

We record 4,496 expert flights and one perturbed flight per expert flight, for a total of 1,883,564 frames. The 80 collection scenes span indoor, building, community, and landscape environments. There are 51 target appearances across pedestrians, robot dogs, motorcycles, and cars, and the test set adds 18 animal appearances. We use 4,051 pairs for training and 445 for validation.

Including test reference flights, EDT-Bench covers 96 scenes and contains 10,016 trajectories and 2,078,438 frames. Each expert and perturbed flight is counted separately.

In 44 collection scenes, at least one target route has a large elevation change, defined as a difference of at least 2\,m between its 5th and 95th height percentiles. Buildings or large structures can block the target in 58 collection scenes. Table~\ref{tab:benchmarks} compares scene and target coverage across aerial tracking benchmarks.

Among the 8,102 training flights, 458 expert and 594 perturbed flights lack a target mask in more than 20\% of frames (Fig.~\ref{fig:dataset}). This includes frames in which the target is hidden or outside the camera view. On those frames, the future expert waypoints still provide a training signal for how to move.

\subsection{Fixed-route evaluation}
Every policy starts from the same drone state and follows the same target and distractor routes. Fixing the actors' motion means that each policy faces the same route events. The policy can still choose its own flight path and may avoid an occlusion that appears in the reference flight.

The test set contains 1,024 episodes and 194,874 reference frames across 61 seen and 16 unseen scenes. Each split has 512 episodes, with 128 per task. STT uses one target, while DT adds similar objects. In DT, 239 of 256 initial masks cover less than 1\% of the image. The median mask covers 0.25\% across all tasks. UTT uses animals absent from training in both splits. OT covers 54 scenes. Each OT reference flight has at least five consecutive occluded frames, and verified occlusion spans over 20\% of the reference duration in 76 of 256 OT episodes.

\subsection{Metrics}
\label{sec:metrics}
A frame counts as valid if the target is visible, its box center is in the image, and its distance falls within the range for its category. An episode succeeds if the drone completes the route without a collision or target-motion failure and ends on a valid frame. Success rate (SR) and collision rate (CR) are the fractions of episodes that succeed or collide. Tracking rate (TR) is the fraction of the reference flight for which tracking is valid. An early stop leaves its denominator unchanged. Mean relative position error (MRPE) averages the Euclidean distance between the actual and desired target-relative positions over valid pose measurements. We average each metric across episodes.

\section{EDT baseline}
\label{sec:method}
\begin{figure*}[t]
 \centering
 \includegraphics[width=\textwidth]{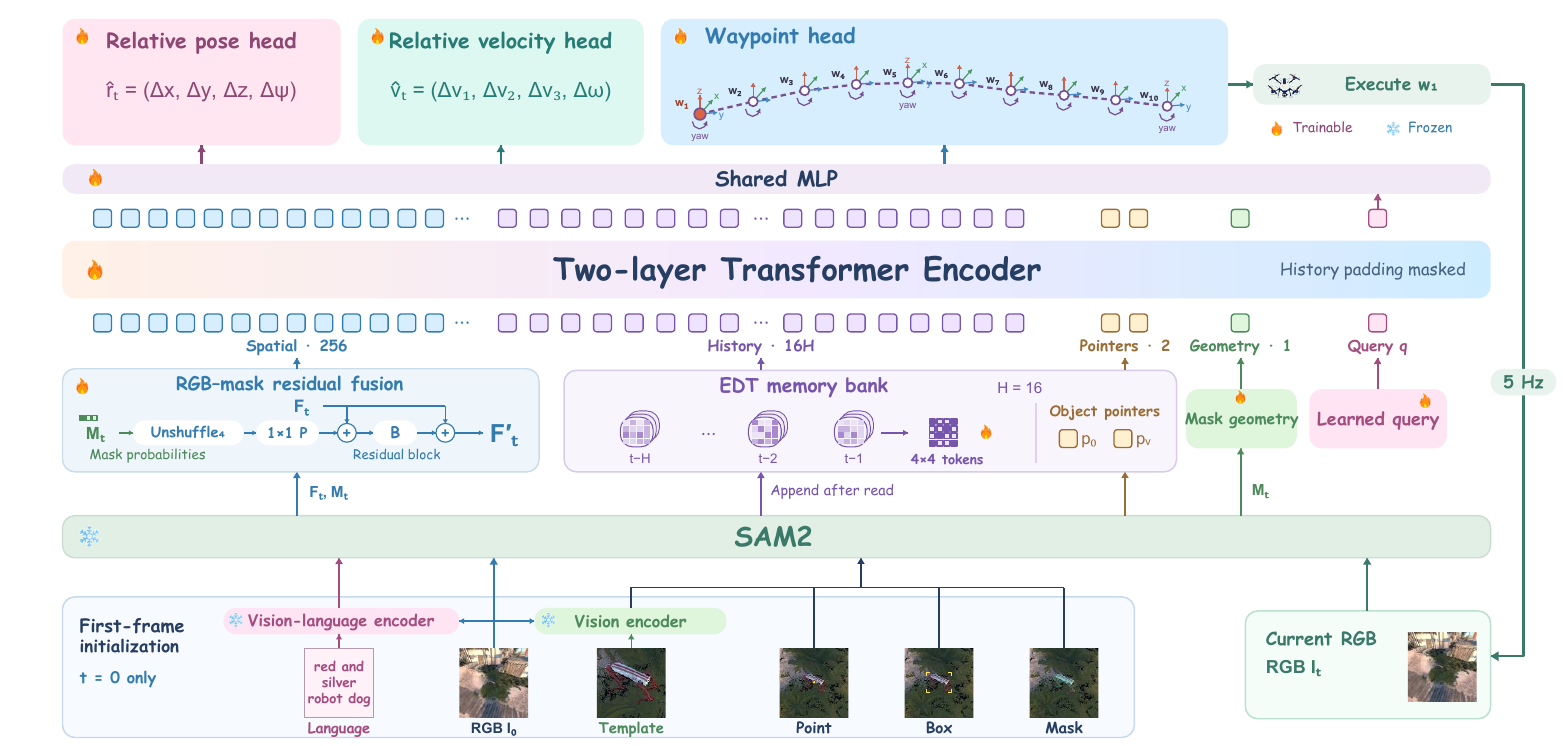}
 \caption{EDT architecture. A prompt initializes SAM2 on the first frame. At each step, EDT combines image and mask features with earlier features in its memory bank. The new map is saved after the read. The query summarizes these features for the waypoint, relative pose, and relative velocity heads. Executing the first waypoint changes the next view.}
 \label{fig:architecture}
\end{figure*}
\subsection{Prompt initialization and visual encoding}
Tracking needs a way to identify the target at the start and keep its identity as it moves. We use SAM2 for both steps because it accepts spatial prompts and carries target information across frames in a memory bank~\citep{ravi2024sam2}. Points and boxes initialize it directly, and a supplied mask serves as the first mask output. SAM2 does not accept language directly, so we use Grounding DINO to locate the target in the first image and pass its box to SAM2~\citep{liu2024groundingdino}. For an image template, a frozen DINOv2 matcher locates the target, with image correlation as a fallback~\citep{oquab2024dinov2}.

After initialization, the frozen SAM2 model follows the target mask through the video. At each step, it provides the image map, predicted mask, and a memory map that includes information about the target mask. As shown in Fig.~\ref{fig:architecture}, EDT also keeps two object pointers. The pointer $p_0$ represents the target selected at initialization. The pointer $p_v$ comes from the last frame in which SAM2 predicted a visible target. Together they give the policy both an initial reference and a more recent view.

\subsection{Waypoint prediction with auxiliary geometric supervision}
\paragraph{Current view and history.}
The target's position guides flight, while the surrounding scene contains obstacles and distractors. To keep both kinds of information, we combine image and mask features through a residual connection:
\begin{equation}
 F_t'=F_t+B\!\left(F_t+P\!\left(\operatorname{Unshuffle}_4(M_t)\right)\right).
 \label{eq:mask}
\end{equation}
Here, $F_t$ is the $256\times16\times16$ image feature map, $M_t$ is the $64\times64$ map of mask probabilities, and $F_t'$ is their fused map. $\operatorname{Unshuffle}_4$ moves each $4\times4$ mask patch into channels at the matching image location. $P$ is a pointwise projection, and $B$ is a residual block. A separate token records mask size, center, spread, box size, and whether any foreground is present. These cues help the action model judge whether the current mask provides a clear target location.

We keep $256$ spatial tokens for the current view and compress each of the preceding $H$ memory maps to a $4\times4$ grid. The stored maps retain information about the target and its surroundings. Position, type, and time embeddings tell the model where and when each token was recorded and what it represents. An attention mask excludes empty history slots. With $H=16$, this gives $3.2$\,s of past observations at the control rate. UAV-Track VLA uses four input frames and CosFly-VLA uses five~\citep{zhang2026uavtrackvla,ren2026cosflyvla}.

\begin{table*}[!t]
\centering
\caption{Daytime cross-scene results on DAT. AOT, D-VAT, and R-VAT are the Cross Scene results reported in DAT v1~\citep{sun2024dat}. EDT uses no DAT training data and initializes from a simulator-projected box. Entries are means and standard deviations. TSR is a fraction and CR is cumulative reward.}
\label{tab:dat}
\small
\setlength{\tabcolsep}{2.0pt}
\begin{tabular}{@{}lcccccccccccc@{}}
\toprule
 & \multicolumn{2}{c}{citystreet} & \multicolumn{2}{c}{desert} & \multicolumn{2}{c}{village} & \multicolumn{2}{c}{downtown} & \multicolumn{2}{c}{lake} & \multicolumn{2}{c}{farmland} \\
\cmidrule(lr){2-3}\cmidrule(lr){4-5}\cmidrule(lr){6-7}\cmidrule(lr){8-9}\cmidrule(lr){10-11}\cmidrule(lr){12-13}
Method & CR & TSR & CR & TSR & CR & TSR & CR & TSR & CR & TSR & CR & TSR \\
\midrule
AOT & 48\raisebox{-.3ex}{\scriptsize\textpm{}5} & 0.24\raisebox{-.3ex}{\scriptsize\textpm{}0.02} & 9\raisebox{-.3ex}{\scriptsize\textpm{}1} & 0.06\raisebox{-.3ex}{\scriptsize\textpm{}0.00} & 52\raisebox{-.3ex}{\scriptsize\textpm{}11} & 0.25\raisebox{-.3ex}{\scriptsize\textpm{}0.03} & 52\raisebox{-.3ex}{\scriptsize\textpm{}6} & 0.28\raisebox{-.3ex}{\scriptsize\textpm{}0.03} & 48\raisebox{-.3ex}{\scriptsize\textpm{}5} & 0.24\raisebox{-.3ex}{\scriptsize\textpm{}0.02} & 49\raisebox{-.3ex}{\scriptsize\textpm{}7} & 0.24\raisebox{-.3ex}{\scriptsize\textpm{}0.02} \\
D-VAT & 49\raisebox{-.3ex}{\scriptsize\textpm{}9} & 0.26\raisebox{-.3ex}{\scriptsize\textpm{}0.04} & 48\raisebox{-.3ex}{\scriptsize\textpm{}8} & 0.27\raisebox{-.3ex}{\scriptsize\textpm{}0.03} & 50\raisebox{-.3ex}{\scriptsize\textpm{}14} & 0.24\raisebox{-.3ex}{\scriptsize\textpm{}0.06} & 8\raisebox{-.3ex}{\scriptsize\textpm{}1} & 0.05\raisebox{-.3ex}{\scriptsize\textpm{}0.00} & 51\raisebox{-.3ex}{\scriptsize\textpm{}14} & 0.25\raisebox{-.3ex}{\scriptsize\textpm{}0.06} & 13\raisebox{-.3ex}{\scriptsize\textpm{}1} & 0.07\raisebox{-.3ex}{\scriptsize\textpm{}0.01} \\
R-VAT & 144\raisebox{-.3ex}{\scriptsize\textpm{}111} & 0.52\raisebox{-.3ex}{\scriptsize\textpm{}0.29} & \textbf{230}\raisebox{-.3ex}{\scriptsize\textpm{}115} & 0.67\raisebox{-.3ex}{\scriptsize\textpm{}0.27} & 156\raisebox{-.3ex}{\scriptsize\textpm{}119} & 0.55\raisebox{-.3ex}{\scriptsize\textpm{}0.31} & 201\raisebox{-.3ex}{\scriptsize\textpm{}121} & 0.64\raisebox{-.3ex}{\scriptsize\textpm{}0.30} & 163\raisebox{-.3ex}{\scriptsize\textpm{}115} & 0.51\raisebox{-.3ex}{\scriptsize\textpm{}0.29} & \textbf{162}\raisebox{-.3ex}{\scriptsize\textpm{}107} & 0.54\raisebox{-.3ex}{\scriptsize\textpm{}0.26} \\
\midrule
EDT & \textbf{189}\raisebox{-.3ex}{\scriptsize\textpm{}97} & \textbf{0.76}\raisebox{-.3ex}{\scriptsize\textpm{}0.18} & 186\raisebox{-.3ex}{\scriptsize\textpm{}80} & \textbf{0.78}\raisebox{-.3ex}{\scriptsize\textpm{}0.17} & \textbf{212}\raisebox{-.3ex}{\scriptsize\textpm{}69} & \textbf{0.77}\raisebox{-.3ex}{\scriptsize\textpm{}0.20} & \textbf{235}\raisebox{-.3ex}{\scriptsize\textpm{}72} & \textbf{0.80}\raisebox{-.3ex}{\scriptsize\textpm{}0.22} & \textbf{190}\raisebox{-.3ex}{\scriptsize\textpm{}87} & \textbf{0.77}\raisebox{-.3ex}{\scriptsize\textpm{}0.09} & 158\raisebox{-.3ex}{\scriptsize\textpm{}89} & \textbf{0.74}\raisebox{-.3ex}{\scriptsize\textpm{}0.18} \\
\bottomrule
\end{tabular}
\end{table*}

\begin{table*}[!t]
\centering
\caption{Closed-loop results on EDT-Bench by scene split. All methods use the same initial boxes. Each scene split contains 512 episodes. Rates are in percent and MRPE is in meters.}
\label{tab:comparison}
\small
\setlength{\tabcolsep}{2.9pt}
\begin{tabular}{@{}lcccccccccccc@{}}
\toprule
 & \multicolumn{4}{c}{Overall} & \multicolumn{4}{c}{Seen scenes} & \multicolumn{4}{c}{Unseen scenes} \\
\cmidrule(lr){2-5}\cmidrule(lr){6-9}\cmidrule(lr){10-13}
Method & SR $\uparrow$ & TR $\uparrow$ & CR $\downarrow$ & MRPE $\downarrow$ & SR $\uparrow$ & TR $\uparrow$ & CR $\downarrow$ & MRPE $\downarrow$ & SR $\uparrow$ & TR $\uparrow$ & CR $\downarrow$ & MRPE $\downarrow$ \\
\midrule
OA-VAT (DP) & 37.60 & 64.65 & 19.04 & 4.497 & 33.98 & 64.49 & 23.83 & 4.331 & 41.21 & 64.80 & \textbf{14.26} & 4.663 \\
FAn & 46.97 & 70.80 & 25.68 & 3.065 & 44.92 & 68.72 & 26.76 & 3.147 & 49.02 & 72.88 & 24.61 & 2.983 \\
GRU & 64.55 & 79.55 & 17.58 & 1.861 & 63.28 & 78.04 & 19.53 & 1.933 & 65.82 & 81.05 & 15.62 & 1.789 \\
EDT (Box) & \textbf{67.68} & \textbf{82.64} & \textbf{16.50} & \textbf{1.665} & \textbf{68.16} & \textbf{81.01} & \textbf{17.77} & \textbf{1.762} & \textbf{67.19} & \textbf{84.27} & 15.23 & \textbf{1.567} \\
\bottomrule
\end{tabular}
\end{table*}

\begin{table}[!t]
\centering
\caption{DAT transfer across weather and lighting. The first three rows are the cross-domain results from DAT v1~\citep{sun2024dat}. The EDT row gives zero-shot means and standard deviations.}
\label{tab:dat-weather}
\small
\setlength{\tabcolsep}{1.5pt}
\begin{tabular}{@{}lcccccc@{}}
\toprule
 & \multicolumn{2}{c}{Night} & \multicolumn{2}{c}{Fog} & \multicolumn{2}{c}{Snow} \\
\cmidrule(lr){2-3}\cmidrule(lr){4-5}\cmidrule(lr){6-7}
Method & CR & TSR & CR & TSR & CR & TSR \\
\midrule
AOT & 42\raisebox{-.3ex}{\scriptsize\textpm{}4} & 0.22\raisebox{-.3ex}{\scriptsize\textpm{}0.02} & 44\raisebox{-.3ex}{\scriptsize\textpm{}7} & 0.22\raisebox{-.3ex}{\scriptsize\textpm{}0.02} & 44\raisebox{-.3ex}{\scriptsize\textpm{}7} & 0.22\raisebox{-.3ex}{\scriptsize\textpm{}0.02} \\
D-VAT & 35\raisebox{-.3ex}{\scriptsize\textpm{}7} & 0.19\raisebox{-.3ex}{\scriptsize\textpm{}0.03} & 37\raisebox{-.3ex}{\scriptsize\textpm{}7} & 0.19\raisebox{-.3ex}{\scriptsize\textpm{}0.03} & 34\raisebox{-.3ex}{\scriptsize\textpm{}6} & 0.19\raisebox{-.3ex}{\scriptsize\textpm{}0.03} \\
R-VAT & \textbf{217}\raisebox{-.3ex}{\scriptsize\textpm{}125} & 0.64\raisebox{-.3ex}{\scriptsize\textpm{}0.32} & \textbf{243}\raisebox{-.3ex}{\scriptsize\textpm{}114} & \textbf{0.76}\raisebox{-.3ex}{\scriptsize\textpm{}0.26} & 178\raisebox{-.3ex}{\scriptsize\textpm{}105} & 0.60\raisebox{-.3ex}{\scriptsize\textpm{}0.26} \\
\midrule
EDT & 192\raisebox{-.3ex}{\scriptsize\textpm{}96} & \textbf{0.78}\raisebox{-.3ex}{\scriptsize\textpm{}0.22} & 197\raisebox{-.3ex}{\scriptsize\textpm{}90} & 0.75\raisebox{-.3ex}{\scriptsize\textpm{}0.18} & \textbf{196}\raisebox{-.3ex}{\scriptsize\textpm{}84} & \textbf{0.76}\raisebox{-.3ex}{\scriptsize\textpm{}0.18} \\
\bottomrule
\end{tabular}
\end{table}

\paragraph{A shared query for geometry and action.}
Relative pose tells the policy where the target is now, while relative velocity tells it how their separation is changing. To teach the action model to use both, we predict them from the same feature vector used to plan the flight:
\begin{align}
 z_t &= \operatorname{LN}\big(\mathcal{E}([C_t,A_t,P_t,B_t,q])_q\big), \label{eq:query}\\
 (\widehat W_t,\widehat r_t,\widehat v_t)
   &= (f_w(G(z_t)),f_r(G(z_t)),f_v(G(z_t))). \label{eq:heads}
\end{align}
Here, $C_t$, $A_t$, $P_t$, and $B_t$ denote the current visual tokens, mask geometry, object pointers, and history tokens. $\mathcal{E}$ is a two-layer Transformer~\citep{vaswani2017attention}, and the subscript $q$ selects the output of the learned query $q$. Layer normalization $\operatorname{LN}$ gives the shared vector $z_t$. A multilayer perceptron (MLP) $G$ feeds the linear heads $f_w$, $f_r$, and $f_v$. Their outputs are the flight waypoints $\widehat W_t$, relative pose $\widehat r_t$, and relative velocity $\widehat v_t$, respectively. Only the waypoints are used for flight control.

\subsection{Training objective}
We supervise the pose and velocity heads using the target's state relative to the drone:
\begin{align}
 r_t&=[R_t(x_t^\star-x_t),\ \wrap(\psi_t^\star-\psi_t)], \label{eq:rel}\\
 v_t&=[R_t(\dot{x}_t^\star-\dot{x}_t),\ \dot\psi_t^\star-\dot\psi_t]. \label{eq:vel}
\end{align}
Here, $x_t^\star,\psi_t^\star$ are the target position and yaw, while $x_t,\psi_t$ are the drone position and yaw. Dots denote linear velocity or yaw rate. As in Eq.~\ref{eq:wp}, $R_t$ rotates the differences into the drone's yaw frame. The pose components in Fig.~\ref{fig:architecture} are $(\Delta x,\Delta y,\Delta z,\Delta\psi)$, while $(\Delta v_1,\Delta v_2,\Delta v_3,\Delta\omega)$ give three linear velocity differences and the yaw-rate difference. We scale prediction errors before applying Smooth L1 and wrap yaw errors for waypoints and pose. The full loss is
\begin{equation}
 \mathcal L = \ell_w + \lambda_1\ell_r + \lambda_2\ell_v .
 \label{eq:loss}
\end{equation}
The terms $\ell_w$, $\ell_r$, and $\ell_v$ supervise waypoints, relative pose, and relative velocity. The weights $\lambda_1$ and $\lambda_2$ set how much the two auxiliary objectives contribute.

\section{Experiments}
\label{sec:experiments}

\subsection{Experimental setup}
\paragraph{Training and inference.}
We train the action model with AdamW~\citep{loshchilov2019adamw} on cached features from frozen SAM2.1 Hiera Base+~\citep{ryali2023hiera}. In Eq.~\ref{eq:loss}, we set the waypoint weight to $1$, the pose weight to $\lambda_1=0.4$, and the velocity weight to $\lambda_2=0.1$. This weighting prioritizes the waypoint objective used for control. The larger of the two auxiliary weights emphasizes the target's current bearing and separation. The smaller velocity weight adds supervision on changes in relative motion. We keep these weights fixed across the main experiments and set the corresponding weight to zero in each loss ablation. At test time, policies receive first-person $256\times256$ RGB images at 5\,Hz.

\paragraph{Matched comparisons.}
The GRU~\citep{cho2014gru} baseline pools each memory map and combines the pooled features over time using the same training data. FAn uses segmentation and visual control~\citep{maalouf2024followanything}. OA-VAT uses its diffusion planner (DP) to recover from occlusion~\citep{sun2026oavat}. All four methods receive the same first-frame boxes and follow the same 1,024 target routes. Prompt comparisons fix the EDT action model and target routes and vary the first-frame target specification.

\begin{table*}[!t]
\centering
\caption{Results on four EDT-Bench tasks, with 256 episodes per task. The last four rows vary the prompt for the same EDT model. Bold marks the best box-prompt results. Rates are in percent and MRPE is in meters.}
\label{tab:task-comparison}
\small
\setlength{\tabcolsep}{1.85pt}
\begin{tabular}{@{}lcccccccccccccccc@{}}
\toprule
 & \multicolumn{4}{c}{STT} & \multicolumn{4}{c}{DT} & \multicolumn{4}{c}{OT} & \multicolumn{4}{c}{UTT} \\
\cmidrule(lr){2-5}\cmidrule(lr){6-9}\cmidrule(lr){10-13}\cmidrule(lr){14-17}
Method & SR $\uparrow$ & TR $\uparrow$ & CR $\downarrow$ & MRPE $\downarrow$ & SR $\uparrow$ & TR $\uparrow$ & CR $\downarrow$ & MRPE $\downarrow$ & SR $\uparrow$ & TR $\uparrow$ & CR $\downarrow$ & MRPE $\downarrow$ & SR $\uparrow$ & TR $\uparrow$ & CR $\downarrow$ & MRPE $\downarrow$ \\
\midrule
OA-VAT (DP) & 38.28 & 66.56 & 25.00 & 4.203 & 41.02 & 69.30 & 17.97 & 4.336 & 12.11 & 45.23 & \textbf{21.09} & 5.737 & 58.98 & 77.49 & \textbf{12.11} & 3.712 \\
FAn & 60.94 & 78.47 & 23.05 & 2.750 & 55.86 & 78.15 & 21.48 & 3.045 & 17.97 & 51.17 & 35.16 & 3.701 & 53.12 & 75.40 & 23.05 & 2.764 \\
GRU & 80.08 & 87.44 & 14.06 & 1.456 & 80.47 & 89.41 & 11.33 & 1.450 & 29.69 & 59.90 & 29.69 & 2.391 & 67.97 & 81.45 & 15.23 & 2.148 \\
EDT (Box) & \textbf{82.42} & \textbf{89.88} & \textbf{11.33} & \textbf{1.272} & \textbf{82.81} & \textbf{91.14} & \textbf{10.16} & \textbf{1.293} & \textbf{33.59} & \textbf{64.23} & 29.69 & \textbf{2.126} & \textbf{71.88} & \textbf{85.32} & 14.84 & \textbf{1.967} \\
\midrule
EDT (Point) & 80.08 & 88.09 & 13.28 & 1.499 & 83.20 & 90.11 & 10.16 & 1.548 & 28.91 & 62.98 & 33.98 & 2.281 & 68.36 & 82.72 & 16.02 & 2.131 \\
EDT (Mask) & 80.86 & 88.93 & 10.94 & 1.518 & 81.25 & 92.13 & 9.77 & 1.381 & 33.20 & 63.39 & 29.30 & 2.284 & 60.55 & 79.84 & 17.58 & 2.413 \\
EDT (Template) & 79.30 & 88.13 & 13.28 & 1.470 & 80.86 & 90.03 & 12.11 & 1.465 & 32.42 & 61.83 & 28.52 & 2.322 & 64.45 & 79.11 & 14.06 & 2.800 \\
EDT (Language) & 79.30 & 86.34 & 11.33 & 1.900 & 59.38 & 68.78 & 10.16 & 3.955 & 34.77 & 61.20 & 28.52 & 2.727 & 53.91 & 70.57 & 15.23 & 4.055 \\
\bottomrule
\end{tabular}
\end{table*}

\subsection{Comparative evaluation}
\paragraph{Zero-shot performance on DAT.}
We test whether EDT can track vehicles in Webots after training only in UnrealZoo. The adapter initializes EDT with the first valid simulator-projected box after warm-up and converts its first waypoint to a DAT command. The daytime comparison covers six maps and four starting bearings. DAT measures cumulative reward (CR), which favors keeping the target near the image center, and tracking success rate (TSR), the fraction of the maximum episode length for which the target stays visible~\citep{sun2024dat}.

EDT reaches a mean TSR of 0.771 across the six maps, compared with 0.57 for R-VAT (Table~\ref{tab:dat}). EDT has higher TSR on every map. Its mean CR is 194.9, compared with the reported 176 for R-VAT, which earns more reward on Desert and Farmland.

In the weather comparison (Table~\ref{tab:dat-weather}), EDT has higher TSR at night and higher scores on both metrics in snow. R-VAT earns more reward at night and leads both metrics in fog. The reference baselines use DAT training and initialization protocols.

\paragraph{Comparison on EDT-Bench.}
EDT leads all four overall metrics among box-initialized methods (Table~\ref{tab:comparison}). It completes 67.68\% of routes, compared with 64.55\% for GRU, 46.97\% for FAn, and 37.60\% for OA-VAT (DP). Compared with GRU, EDT also improves TR from 79.55\% to 82.64\% and reduces MRPE from 1.861\,m to 1.665\,m.

\paragraph{Scene and target generalization.}
EDT reaches 68.16\% SR in seen scenes and 67.19\% in unseen scenes. In unseen scenes, its MRPE is 1.567\,m, compared with 1.789\,m for GRU. OA-VAT has the lowest collision rate on this split. Across the four tasks, EDT has the lowest MRPE among box-initialized methods and reaches 71.88\% SR on UTT (Table~\ref{tab:task-comparison}). When both the scene and target type are unseen, EDT and GRU tie at 71.09\% SR, with MRPE of 1.975 and 2.182\,m, respectively.

\paragraph{Initialization with distractors.}
We vary only the first-frame prompt for EDT (Table~\ref{tab:task-comparison}). On DT, box, point, mask, and template prompts yield 80.86--83.20\% SR, compared with 59.38\% for language. The box gives the lowest MRPE, while the mask gives the highest TR. A prompt that points to a specific image region can help when several targets match the same description.

\subsection{Ablations}
\begin{figure*}[t]
\centering
\includegraphics[width=.95\textwidth]{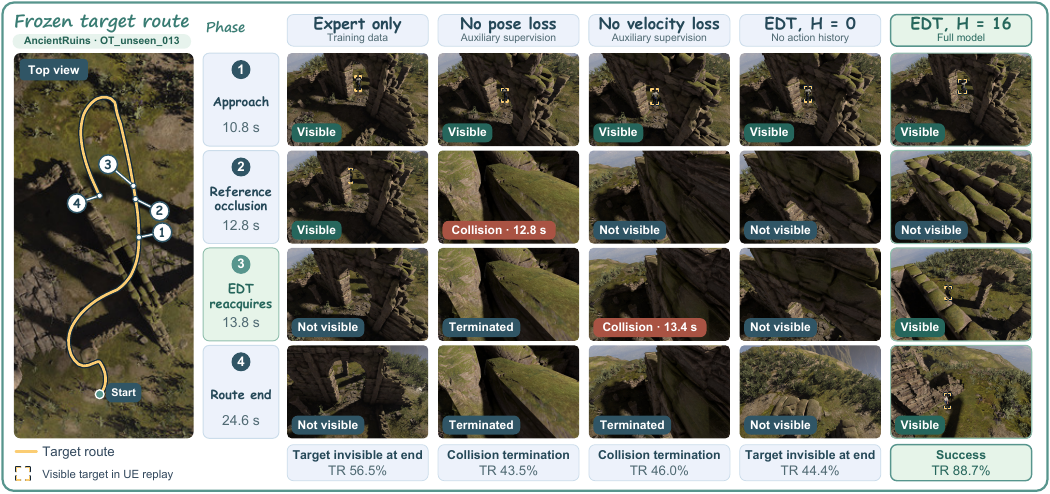}
\caption{Held-out AncientRuins episode (OT\_unseen\_013). All runs share the initial box and target route. The ``Expert only'' panel uses a model trained on expert trajectories alone. Numbers align route positions with replay views. Red labels give actual impact times. Terminated panels repeat the impact view. Outcomes and TR are from the rollout logs.}
\label{fig:ot_cases}
\end{figure*}

\begin{table}[!t]
\centering
\caption{Ablations on all 1,024 box-initialized episodes. Full EDT uses $H=16$ and paired trajectories. Each other row changes one setting. Rates are percentages and MRPE is in meters.}
\label{tab:ablation-formal}
\setlength{\tabcolsep}{4pt}
\begin{tabular}{@{}lcccc@{}}
\toprule
Variant & SR $\uparrow$ & TR $\uparrow$ & CR $\downarrow$ & MRPE $\downarrow$ \\
\midrule
EDT & 67.68 & 82.64 & 16.50 & 1.665 \\
Expert data only & 61.04 & 79.40 & 15.72 & 2.191 \\
No pose loss & 66.60 & 81.88 & 15.53 & 1.910 \\
No velocity loss & 62.40 & 79.38 & 18.16 & 1.954 \\
$H=0$ & 65.23 & 80.61 & 18.65 & 1.861 \\
$H=8$ & 67.09 & 82.33 & 17.09 & 1.778 \\
$H=32$ & 61.04 & 79.16 & 18.16 & 1.916 \\
\bottomrule
\end{tabular}
\end{table}

\paragraph{Training data and auxiliary supervision.}
Removing either auxiliary loss increases MRPE (Table~\ref{tab:ablation-formal}). Removing pose supervision raises MRPE from 1.665 to 1.910\,m while reducing CR from 16.50\% to 15.53\%. Removing velocity supervision raises MRPE to 1.954\,m and lowers SR from 67.68\% to 62.40\%. Training only on expert trajectories lowers SR to 61.04\% and also uses fewer observations.

\paragraph{Action history under occlusion.}
\begin{table}[!t]
\centering
\caption{Ablations on OT. The full OT subset has 256 episodes. The long-occlusion column uses the 88 routes with at least 5~s of contiguous reference occlusion. Full EDT uses $H=16$. Rates are percentages and MRPE is in meters.}
\label{tab:history}
\small
\setlength{\tabcolsep}{2pt}
\begin{tabular}{@{}lccccc@{}}
\toprule
Variant & SR $\uparrow$ & TR $\uparrow$ & CR $\downarrow$ & MRPE $\downarrow$ & \shortstack{Long OT\\SR} \\
\midrule
EDT & 33.59 & 64.23 & 29.69 & 2.126 & 20.45 \\
Expert data only & 20.31 & 56.11 & 31.25 & 2.804 & 12.50 \\
No pose loss & 33.59 & 62.31 & 26.95 & 2.370 & 22.73 \\
No velocity loss & 25.00 & 59.89 & 35.94 & 2.293 & 9.09 \\
$H=0$ & 21.09 & 56.54 & 35.94 & 2.682 & 9.09 \\
$H=8$ & 27.73 & 61.16 & 32.81 & 2.392 & 18.18 \\
$H=32$ & 27.34 & 58.88 & 30.08 & 2.392 & 11.36 \\
\bottomrule
\end{tabular}
\end{table}

With $H=0$, the action model has no history, but SAM2 retains its memory and object pointers. On OT, $H=16$ raises SR from 21.09\% to 33.59\% and lowers CR from 35.94\% to 29.69\% (Table~\ref{tab:history}). On 88 routes with at least 5\,s of continuous occlusion in the reference flight, SR rises from 9.09\% to 20.45\%. The longer $H=32$ window trails $H=16$ on OT and overall. Removing velocity supervision lowers OT success to 25.00\%. Removing pose supervision leaves OT success unchanged and increases the following error.

\paragraph{Failure modes under occlusion.}
EDT completes 86 of the 256 OT episodes. Of the failed episodes, 76 end in collision, 23 reach the consecutive-invalid-frame limit, and 71 finish the route without a valid final observation. In 65 of those 71 episodes, the target is invisible in the final frame. This breakdown distinguishes early stops from runs that continue flying yet fail to recover the target by the end. Among the 76 routes with verified occlusion over 20\% of the reference duration, the full model succeeds on 10 routes.

\paragraph{Qualitative comparison.}
Fig.~\ref{fig:ot_cases} shows different outcomes along the same route. In AncientRuins, the target is hidden from EDT at 12.8\,s and comes back into view at 13.8\,s. EDT completes the route with 88.7\% TR. Without action history, the run ends with the target invisible and 44.4\% TR. The model trained on expert data only also ends with the target invisible, even though the target is visible at 12.8\,s. The variants without pose and velocity supervision collide at 12.8\,s and 13.4\,s, respectively.

\section{Conclusion and limitations}
\label{sec:conclusion}
EDT-Bench provides paired expert and perturbed trajectories for training target-following and recovery policies. Its five prompts and fixed-route protocol support controlled evaluation across scenes and target categories by replaying the same target and distractor motion. EDT establishes a reference policy that combines frozen visual representations, action history, and auxiliary geometric supervision. Its history improves success on occlusion routes, while prolonged occlusion remains difficult.

The expert's local clearance checks and finite viewpoint search limit training coverage. Evaluation with reactive targets, real flight dynamics, and camera sensing remains open.

\clearpage
\phantomsection\label{sec:main-end}
\section{LLM Usage Statement}
\label{sec:llm-usage}
We used GPT-series LLMs through OpenAI Codex for manuscript language editing and translation, LaTeX preparation, and code implementation and debugging, including scripts for figures and descriptive statistics. The tools also assisted with literature organization and checks of existing code and experiment records. All use was directed and supervised by the authors, who reviewed all edits and rigorously checked the assisted code. The models did not conduct autonomous research.

The authors take full responsibility for the paper and code.

\phantomsection\label{sec:references}
{\small
\bibliographystyle{ieeenat_fullname}
\bibliography{main}
}
\clearpage
\appendix
\setcounter{figure}{0}
\setcounter{table}{0}
\setcounter{equation}{0}
\renewcommand{\thefigure}{S\arabic{figure}}
\renewcommand{\thetable}{S\arabic{table}}
\renewcommand{\theequation}{S\arabic{equation}}
\renewcommand{\theHfigure}{supp.\arabic{figure}}
\renewcommand{\theHtable}{supp.\arabic{table}}
\renewcommand{\theHequation}{supp.\arabic{equation}}
\twocolumn[%
  \begin{center}
    {\pdfbookmark[0]{Supplementary Material}{supplement}}
    \Large\bfseries Supplementary Material
  \end{center}
  \vspace{1em}
]
\newcommand{\supTrain}{%
\centering\small
\caption{Expert and perturbed demonstrations by split. Episode lengths are in frames.}
\label{tab:supTrain}
\setlength{\tabcolsep}{3pt}
\begin{tabular}{@{}lrrrrrrrrrr@{}}
\toprule
 &  &  & \multicolumn{4}{c}{Expert views} & \multicolumn{4}{c}{Perturbed views} \\
\cmidrule(lr){4-7}\cmidrule(lr){8-11}
Split & Maps & Pairs & Frames & Min. & Med. & Max. & Frames & Min. & Med. & Max. \\
\midrule
Training & 80 & 4,051 & 865,343 & 50 & 188 & 500 & 827,203 & 50 & 178 & 490 \\
Validation & 78 & 445 & 97,619 & 50 & 194 & 500 & 93,399 & 50 & 184 & 490 \\
\bottomrule
\end{tabular}
}

\newcommand{\supCategory}{%
\centering\small
\caption{Target composition of the demonstrations and the test set. Seen and unseen refer to test maps.}
\label{tab:supCategory}
\setlength{\tabcolsep}{3pt}
\begin{tabular}{@{}l*{4}{>{\centering\arraybackslash}p{.13\columnwidth}}@{}}
\toprule
 & \multicolumn{2}{c}{Demo pairs} & \multicolumn{2}{c}{Test episodes} \\
\cmidrule(lr){2-3}\cmidrule(lr){4-5}
Category & Train & Val. & Seen & Unseen \\
\midrule
Person & 2665 & 298 & 243 & 272 \\
Robot dog & 640 & 71 & 65 & 69 \\
Motorcycle & 458 & 45 & 42 & 16 \\
Car & 288 & 31 & 34 & 27 \\
Small animal & 0 & 0 & 119 & 119 \\
Large animal & 0 & 0 & 9 & 9 \\
\bottomrule
\end{tabular}
}

\newcommand{\supCoverage}{%
\centering\small
\caption{Test coverage by task. Cells list seen/unseen counts. Length is measured in frames.}
\label{tab:supCoverage}
\setlength{\tabcolsep}{1.5pt}
\begin{tabular}{@{}lrrrr@{}}
\toprule
Statistic & STT & DT & OT & UTT \\
\midrule
Episodes & 128/128 & 128/128 & 128/128 & 128/128 \\
Maps & 48/16 & 47/15 & 43/11 & 55/16 \\
Ref. frames & 24239/22849 & 23480/22423 & 27812/24083 & 26206/23782 \\
Med. length & 165.5/142 & 156/136 & 189/150.5 & 174/143 \\
\bottomrule
\end{tabular}
}

\newcommand{\supScores}{%
\centering\small
\caption{EDT-Bench results by task and scene split. Each block uses the same 128 episodes and identical initial boxes across methods. Rates are percentages and MRPE is in meters.}
\label{tab:supScores}
\setlength{\tabcolsep}{3pt}
\begin{tabular}{@{}clcccccccc@{}}
\toprule
 &  & \multicolumn{4}{c}{Seen scenes} & \multicolumn{4}{c}{Unseen scenes} \\
\cmidrule(lr){3-6}\cmidrule(lr){7-10}
Task & Method & SR & TR & CR & MRPE & SR & TR & CR & MRPE \\
\midrule
\raisebox{-1.5\normalbaselineskip}[0pt][0pt]{STT} & OA-VAT (DP) & 31.25 & 66.69 & 31.25 & 4.204 & 45.31 & 66.43 & 18.75 & 4.202 \\
 & FAn & 56.25 & 76.35 & 24.22 & 2.888 & 65.62 & 80.60 & 21.88 & 2.611 \\
 & GRU & 82.03 & 88.43 & 13.28 & 1.450 & 78.12 & 86.45 & 14.84 & 1.462 \\
 & EDT & 84.38 & 90.06 & 10.94 & 1.262 & 80.47 & 89.70 & 11.72 & 1.282 \\
\midrule
\raisebox{-1.5\normalbaselineskip}[0pt][0pt]{DT} & OA-VAT (DP) & 39.84 & 72.38 & 19.53 & 4.097 & 42.19 & 66.23 & 16.41 & 4.575 \\
 & FAn & 56.25 & 77.25 & 22.66 & 3.091 & 55.47 & 79.05 & 20.31 & 2.998 \\
 & GRU & 80.47 & 89.90 & 11.72 & 1.435 & 80.47 & 88.91 & 10.94 & 1.464 \\
 & EDT & 84.38 & 91.74 & 9.38 & 1.339 & 81.25 & 90.55 & 10.94 & 1.247 \\
\midrule
\raisebox{-1.5\normalbaselineskip}[0pt][0pt]{OT} & OA-VAT (DP) & 16.41 & 47.97 & 27.34 & 5.112 & 7.81 & 42.50 & 14.84 & 6.362 \\
 & FAn & 18.75 & 48.94 & 32.81 & 3.817 & 17.19 & 53.40 & 37.50 & 3.585 \\
 & GRU & 25.78 & 54.60 & 34.38 & 2.733 & 33.59 & 65.20 & 25.00 & 2.049 \\
 & EDT & 31.25 & 58.36 & 32.81 & 2.487 & 35.94 & 70.09 & 26.56 & 1.766 \\
\midrule
\raisebox{-1.5\normalbaselineskip}[0pt][0pt]{UTT} & OA-VAT (DP) & 48.44 & 70.91 & 17.19 & 3.911 & 69.53 & 84.07 & 7.03 & 3.514 \\
 & FAn & 48.44 & 72.34 & 27.34 & 2.791 & 57.81 & 78.45 & 18.75 & 2.737 \\
 & GRU & 64.84 & 79.24 & 18.75 & 2.113 & 71.09 & 83.66 & 11.72 & 2.182 \\
 & EDT & 72.66 & 83.88 & 17.97 & 1.959 & 71.09 & 86.76 & 11.72 & 1.975 \\
\bottomrule
\end{tabular}
}

\newcommand{\supOcclusion}{%
\centering\small
\caption{OT results by action history and longest reference occlusion. Occlusion lengths and history windows are in frames, rates are percentages, and MRPE is in meters.}
\label{tab:supOcclusion}
\setlength{\tabcolsep}{2.0pt}
\begin{tabular}{@{}ccccccccccccc@{}}
\toprule
 & \multicolumn{4}{c}{$[5,14]$ ($n=121$)} & \multicolumn{4}{c}{$[15,24]$ ($n=47$)} & \multicolumn{4}{c}{$\geq25$ ($n=88$)} \\
\cmidrule(lr){2-5}\cmidrule(lr){6-9}\cmidrule(lr){10-13}
History & SR & TR & CR & MRPE & SR & TR & CR & MRPE & SR & TR & CR & MRPE \\
\midrule
$H=0$ & 31.40 & 65.32 & 24.79 & 2.876 & 17.02 & 59.29 & 36.17 & 2.368 & 9.09 & 43.00 & 51.14 & 2.583 \\
$H=8$ & 34.71 & 68.16 & 26.45 & 2.358 & 27.66 & 67.27 & 27.66 & 2.181 & 18.18 & 48.28 & 44.32 & 2.550 \\
$H=16$ & 43.80 & 69.69 & 23.97 & 2.059 & 31.91 & 67.89 & 29.79 & 1.754 & 20.45 & 54.75 & 37.50 & 2.419 \\
$H=32$ & 41.32 & 69.11 & 25.62 & 2.035 & 21.28 & 61.37 & 29.79 & 2.289 & 11.36 & 43.48 & 36.36 & 2.939 \\
\bottomrule
\end{tabular}
}

\newcommand{\supOutcomes}{%
\centering\small
\caption{Outcome counts on 256 OT episodes. Endpoint failure means the route finished but the final frame was invalid.}
\label{tab:supOutcomes}
\setlength{\tabcolsep}{2pt}
\begin{tabular}{@{}lrrrrr@{}}
\toprule
Variant & Success & Crash & Lost & End & Other \\
\midrule
Full EDT & 86 & 76 & 23 & 71 & 0 \\
Expert only & 52 & 80 & 32 & 91 & 1 \\
No pose loss & 86 & 69 & 23 & 78 & 0 \\
No velocity loss & 64 & 92 & 25 & 75 & 0 \\
$H=0$ & 54 & 92 & 30 & 80 & 0 \\
$H=8$ & 71 & 84 & 21 & 80 & 0 \\
$H=32$ & 70 & 77 & 30 & 79 & 0 \\
\bottomrule
\end{tabular}
}

\newcommand{\supAblations}{%
\centering\small
\caption{Ablations by task. Each task uses 256 matched box-prompt episodes. Rates are percentages and MRPE is in meters.}
\label{tab:supAblations}
\setlength{\tabcolsep}{1.1pt}
\begin{tabular}{@{}lcccccccccccccccc@{}}
\toprule
 & \multicolumn{4}{c}{STT} & \multicolumn{4}{c}{DT} & \multicolumn{4}{c}{OT} & \multicolumn{4}{c}{UTT} \\
\cmidrule(lr){2-5}\cmidrule(lr){6-9}\cmidrule(lr){10-13}\cmidrule(lr){14-17}
Variant & SR & TR & CR & MRPE & SR & TR & CR & MRPE & SR & TR & CR & MRPE & SR & TR & CR & MRPE \\
\midrule
Full EDT & 82.42 & 89.88 & 11.33 & 1.272 & 82.81 & 91.14 & 10.16 & 1.293 & 33.59 & 64.23 & 29.69 & 2.126 & 71.88 & 85.32 & 14.84 & 1.967 \\
Expert only & 77.73 & 88.55 & 10.94 & 1.789 & 77.73 & 89.48 & 8.98 & 1.873 & 20.31 & 56.11 & 31.25 & 2.804 & 68.36 & 83.44 & 11.72 & 2.296 \\
No pose loss & 83.59 & 91.16 & 9.77 & 1.449 & 81.25 & 90.44 & 10.16 & 1.578 & 33.59 & 62.31 & 26.95 & 2.370 & 67.97 & 83.59 & 15.23 & 2.241 \\
No velocity loss & 79.30 & 87.24 & 13.28 & 1.550 & 80.08 & 88.56 & 10.55 & 1.602 & 25.00 & 59.89 & 35.94 & 2.293 & 65.23 & 81.82 & 12.89 & 2.372 \\
$H=0$ & 81.64 & 89.44 & 12.50 & 1.472 & 85.55 & 92.09 & 9.38 & 1.474 & 21.09 & 56.54 & 35.94 & 2.682 & 72.66 & 84.38 & 16.80 & 1.816 \\
$H=8$ & 82.81 & 90.70 & 12.11 & 1.322 & 82.81 & 90.49 & 10.94 & 1.450 & 27.73 & 61.16 & 32.81 & 2.392 & 75.00 & 86.98 & 12.50 & 1.948 \\
$H=32$ & 75.39 & 86.11 & 15.62 & 1.511 & 78.12 & 89.06 & 10.55 & 1.613 & 27.34 & 58.88 & 30.08 & 2.392 & 63.28 & 82.58 & 16.41 & 2.147 \\
\bottomrule
\end{tabular}
}

\newcommand{\supAblationSplits}{%
\centering\small
\caption{Ablations by scene split, with 512 matched box-prompt episodes per split. Rates are percentages and MRPE is in meters.}
\label{tab:supAblationSplits}
\setlength{\tabcolsep}{3pt}
\begin{tabular}{@{}lcccccccc@{}}
\toprule
 & \multicolumn{4}{c}{Seen scenes} & \multicolumn{4}{c}{Unseen scenes} \\
\cmidrule(lr){2-5}\cmidrule(lr){6-9}
Variant & SR & TR & CR & MRPE & SR & TR & CR & MRPE \\
\midrule
Full EDT & 68.16 & 81.01 & 17.77 & 1.762 & 67.19 & 84.27 & 15.23 & 1.567 \\
Expert only & 60.35 & 77.57 & 17.58 & 2.353 & 61.72 & 81.22 & 13.87 & 2.029 \\
No pose loss & 64.65 & 79.38 & 16.99 & 1.992 & 68.55 & 84.37 & 14.06 & 1.828 \\
No velocity loss & 57.62 & 74.71 & 21.68 & 2.188 & 67.19 & 84.05 & 14.65 & 1.720 \\
$H=0$ & 61.91 & 77.61 & 23.05 & 2.065 & 68.55 & 83.62 & 14.26 & 1.658 \\
$H=8$ & 67.38 & 80.53 & 18.36 & 1.884 & 66.80 & 84.13 & 15.82 & 1.672 \\
$H=32$ & 59.38 & 77.30 & 20.70 & 1.976 & 62.70 & 81.01 & 15.62 & 1.856 \\
\bottomrule
\end{tabular}
}

\newcommand{\supDat}{%
\centering\small
\caption{Zero-shot evaluation on DAT. Each map and condition uses 40 runs per metric, with 240 in each pooled cell. Entries are mean and population standard deviation.}
\label{tab:supDat}
\setlength{\tabcolsep}{2pt}
\begin{tabular}{@{}lcccccccc@{}}
\toprule
 & \multicolumn{2}{c}{Day} & \multicolumn{2}{c}{Night} & \multicolumn{2}{c}{Fog} & \multicolumn{2}{c}{Snow} \\
\cmidrule(lr){2-3}\cmidrule(lr){4-5}\cmidrule(lr){6-7}\cmidrule(lr){8-9}
Map & CR & TSR & CR & TSR & CR & TSR & CR & TSR \\
\midrule
CityStreet & \(188.6\pm97.0\) & \(0.763\pm0.180\) & \(188.2\pm103.2\) & \(0.737\pm0.266\) & \(172.1\pm103.6\) & \(0.669\pm0.230\) & \(175.6\pm98.4\) & \(0.725\pm0.187\) \\
Desert & \(185.8\pm80.4\) & \(0.776\pm0.172\) & \(208.9\pm82.8\) & \(0.794\pm0.212\) & \(180.3\pm87.1\) & \(0.721\pm0.199\) & \(194.0\pm80.5\) & \(0.712\pm0.218\) \\
Village & \(212.3\pm68.9\) & \(0.772\pm0.200\) & \(185.8\pm73.5\) & \(0.789\pm0.198\) & \(204.4\pm76.4\) & \(0.791\pm0.164\) & \(195.5\pm82.9\) & \(0.801\pm0.137\) \\
Downtown & \(235.3\pm71.7\) & \(0.802\pm0.215\) & \(220.3\pm110.8\) & \(0.867\pm0.245\) & \(247.4\pm80.6\) & \(0.820\pm0.181\) & \(237.4\pm73.1\) & \(0.813\pm0.205\) \\
Lake & \(190.0\pm87.3\) & \(0.772\pm0.094\) & \(196.9\pm98.8\) & \(0.738\pm0.231\) & \(202.7\pm75.9\) & \(0.779\pm0.070\) & \(185.0\pm79.1\) & \(0.764\pm0.131\) \\
Farmland & \(157.7\pm88.7\) & \(0.741\pm0.184\) & \(152.7\pm85.2\) & \(0.773\pm0.147\) & \(173.7\pm87.3\) & \(0.747\pm0.143\) & \(190.2\pm71.5\) & \(0.764\pm0.135\) \\
Pooled & \(194.9\pm86.3\) & \(0.771\pm0.179\) & \(192.1\pm95.7\) & \(0.783\pm0.224\) & \(196.8\pm89.5\) & \(0.755\pm0.179\) & \(196.3\pm83.7\) & \(0.763\pm0.176\) \\
\bottomrule
\end{tabular}
}

\newcommand{\supGalleryFigure}{%
\centering
\includegraphics[width=.79\textwidth]{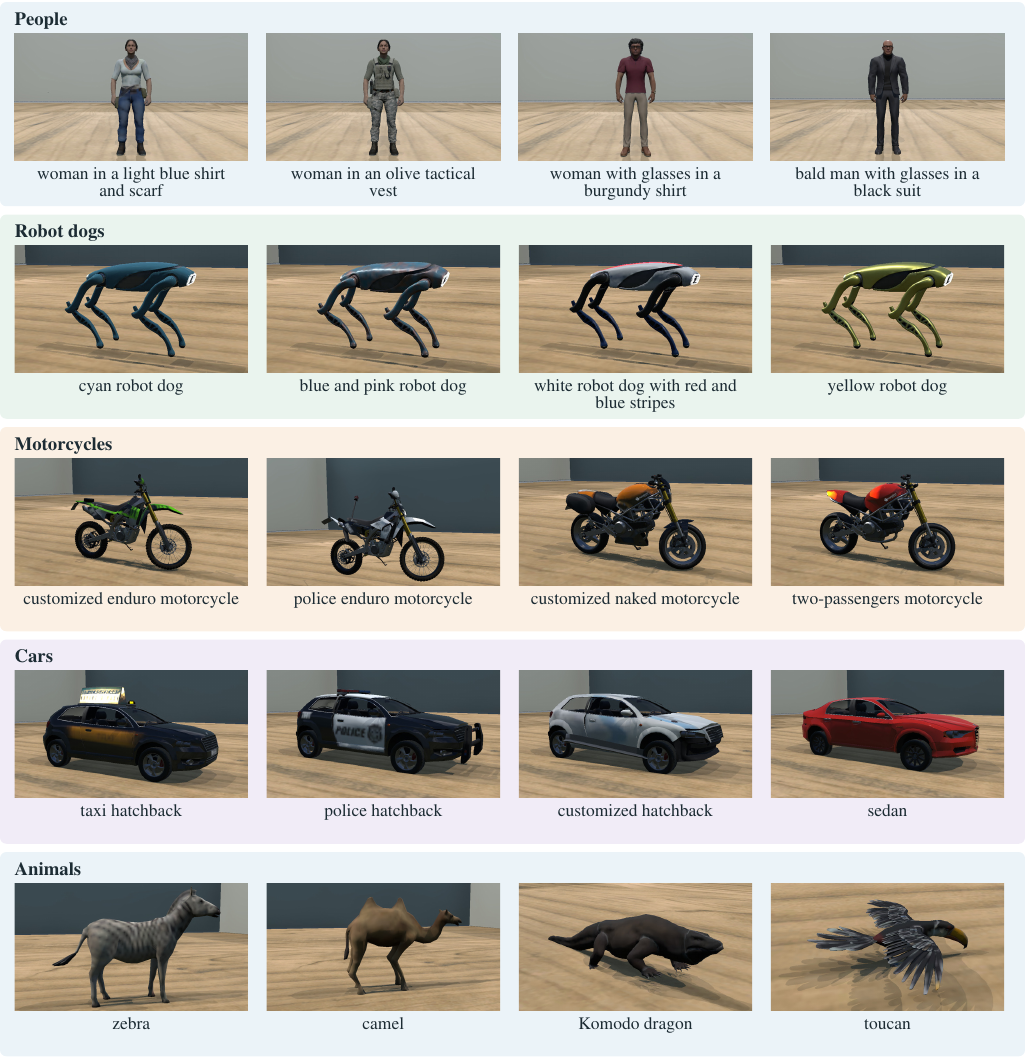}
\caption{Target appearance gallery. UnrealZoo renders at native resolution show people, robot dogs, motorcycles, cars, and held-out animals. The descriptions reproduce the corresponding dataset prompts.}
\label{fig:supGallery}
}

\newcommand{\supTrainingFigure}{%
\centering
\includegraphics[page=1,width=.745\textwidth]{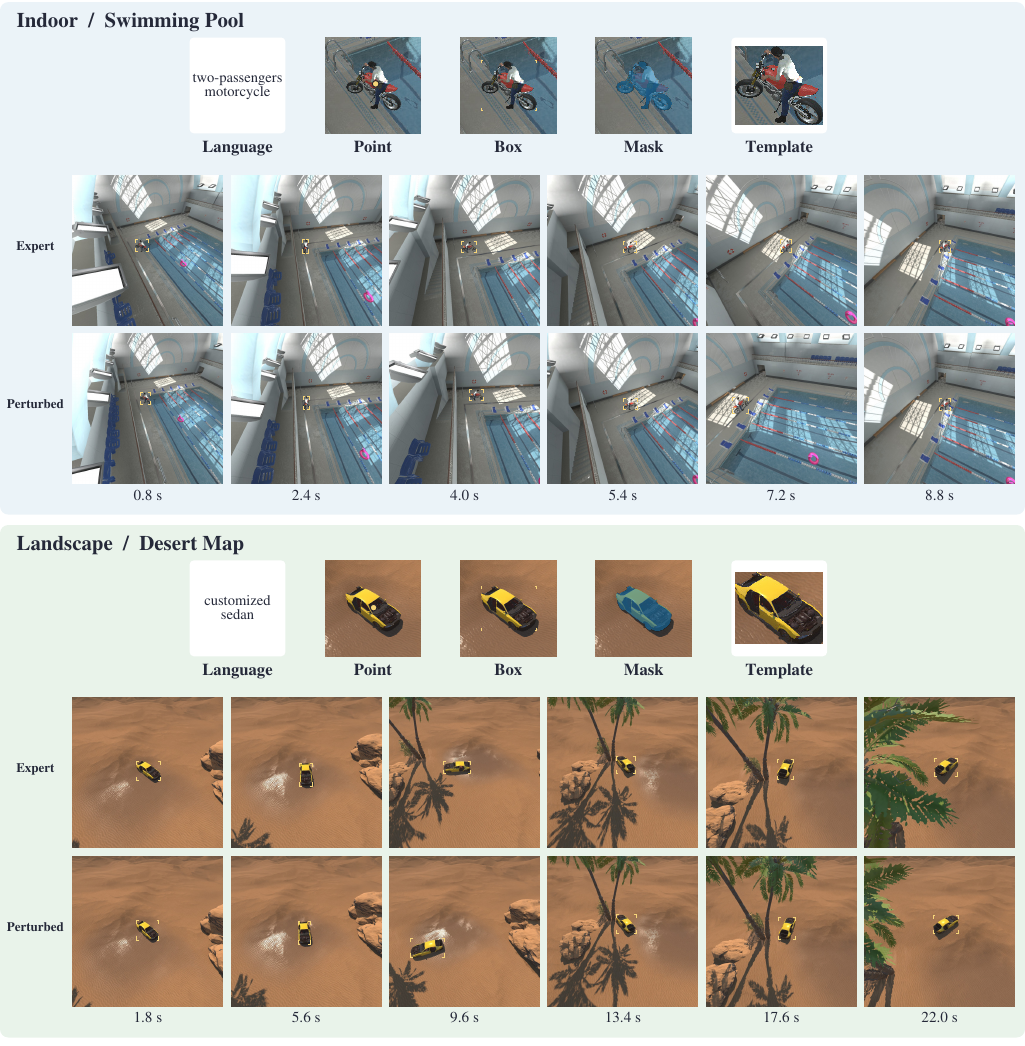}
\caption{Paired expert and perturbed training views at six matching timestamps. Yellow corners mark the target. Each scene shows all five initialization prompts. This page shows the indoor and landscape examples.}
\label{fig:supTraining}
}

\newcommand{\supTrainingFigureContinued}{%
\centering
\includegraphics[page=2,width=.745\textwidth]{fig/sup_train_sequences.pdf}\par\smallskip
{\small \textbf{Figure~\ref{fig:supTraining}} continued. Pedestrian and robot dog demonstrations in building and community scenes.}
}

\newcommand{\supRolloutFigure}{%
\centering
\includegraphics[width=.90\textwidth]{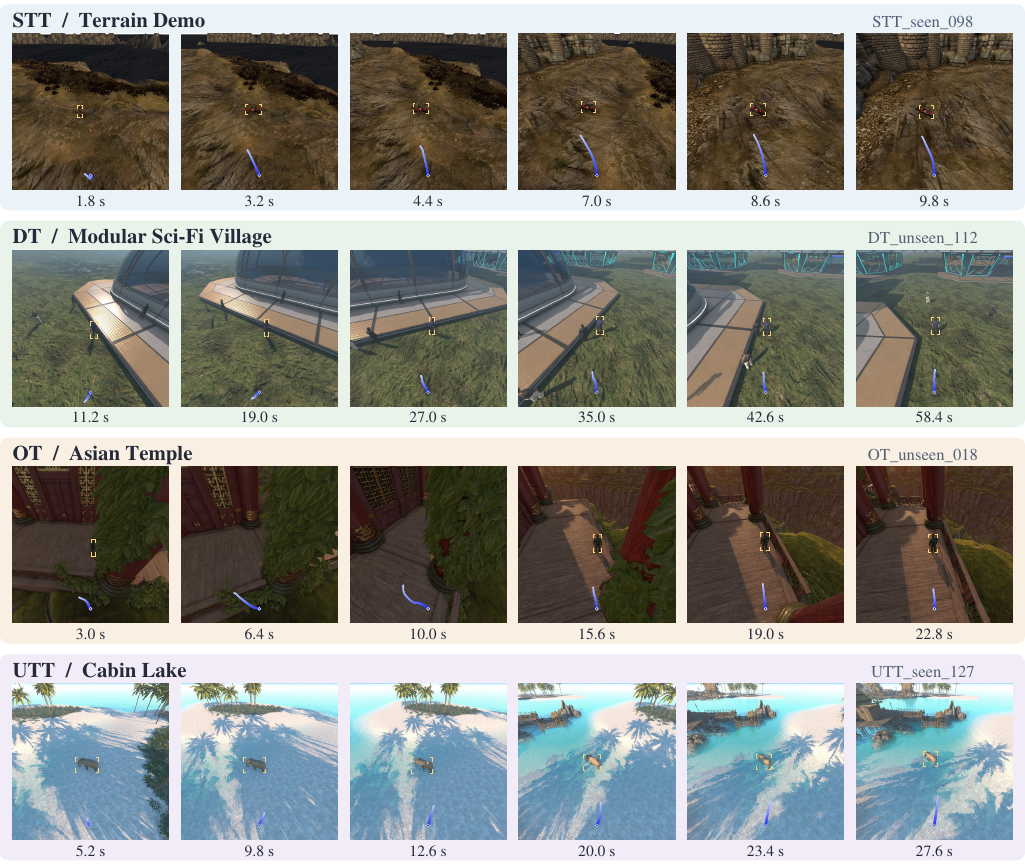}
\caption{Closed-loop EDT rollouts on STT, DT, OT, and UTT. Each task shows six frames rendered at the recorded UAV poses of a single rollout. Yellow corner brackets mark visible targets. Blue curves show the UAV path over the next two seconds in the current camera yaw frame.}
\label{fig:supRollouts}
}

\newcommand{\supDatTraceFigure}{%
\centering
\includegraphics[width=.96\textwidth,height=.925\textheight,keepaspectratio]{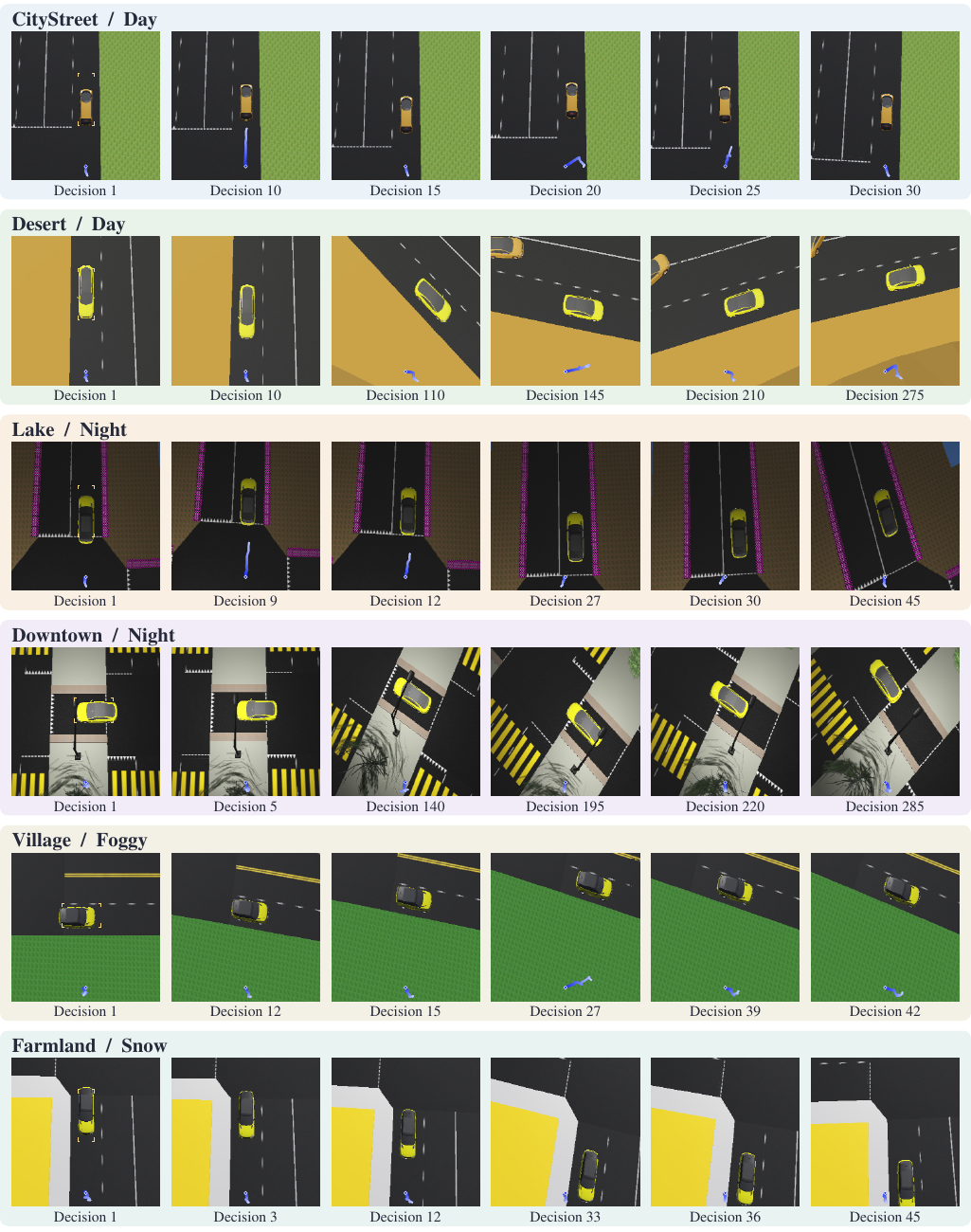}
\caption{Zero-shot EDT inference on DAT in daytime, nighttime, fog, and snow. Each of the six scenes shows six RGB frames from a single run of the reported checkpoint. Yellow corner brackets mark the initialization target. Blue gradient curves show the predicted waypoints in the current camera yaw frame, using the same display convention as the main paper.}
\label{fig:supDatTrace}
}

\newcommand{\supLayout}{%
\centering\small
\caption{EDT-Bench episode directories and files.}
\label{tab:supLayout}
\setlength{\tabcolsep}{4pt}
\begin{tabular}{@{}>{\raggedright\arraybackslash}p{.23\columnwidth}>{\raggedright\arraybackslash}p{\dimexpr.77\columnwidth-2\tabcolsep\relax}@{}}
\toprule
\multicolumn{2}{@{}l@{}}{\textbf{Paired demonstrations}} \\
Expert & \textnormal{\detokenize{unrealzoo_uav_tracking/}}\newline
         \hspace*{.6em}\textnormal{\detokenize{<scene>/<episode>/}} \\
Perturbed & \textnormal{\detokenize{unrealzoo_uav_tracking_augmented/}}\newline
            \hspace*{.6em}\textnormal{\detokenize{<split>/<scene>/<episode>/}} \\
Frames & \textnormal{\detokenize{frames.jsonl, rgb/<frame>.jpg}} \\
Prompts & \textnormal{\detokenize{prompts.json, template.jpg, prompt_mask.png}} \\
Trajectories & \textnormal{\detokenize{trajectory_expert.jsonl}} (expert)\newline
               \textnormal{\detokenize{trajectory_perturbed.jsonl}} (perturbed) \\
Metadata & \textnormal{\detokenize{meta.json, quality_report.json}} \\
\midrule
\multicolumn{2}{@{}l@{}}{\textbf{Test episodes}} \\
Index & \textnormal{\detokenize{manifest.jsonl}} $\rightarrow$ \textnormal{\detokenize{episodes/<episode_id>/}} \\
Setup & \textnormal{\detokenize{episode.json}} \\
Prompts & \textnormal{\detokenize{prompts.json, template.jpg, mask.png}} \\
Trajectories & \textnormal{\detokenize{target_trajectory.json}}\newline
               \textnormal{\detokenize{distractor_trajectories.json}} (DT) \\
\bottomrule
\end{tabular}
}

\section{EDT-Bench Details}
\label{sec:sup-data}

\subsection{Training Set Details}
\paragraph{Episode files.}
Use \textnormal{\detokenize{dataset_split.json}} and the scene and episode IDs to locate the two views of each demonstration (Table~\ref{tab:supLayout}). Within each view, frame indices and timestamps align the RGB images, annotations, and trajectory records. Boxes and visibility labels are specific to the recorded view.

\begin{table}[!b]
\supLayout
\end{table}

The trajectory records contain UAV and target poses, velocities, relative state, and future waypoint offsets. Positions are in meters and yaw is in degrees. The perturbed records also contain requested and measured camera poses, perturbation type and strength, and target replay error.

\paragraph{Coverage and examples.}
Table~\ref{tab:supTrain} summarizes the expert and perturbed recordings. A perturbed frame is kept only if it has a complete window of future expert waypoints. For unpadded routes, the final 10 expert frames supply waypoint labels for earlier observations and are omitted from the perturbed record. Table~\ref{tab:supCategory} compares the target category distributions of demonstrations and test episodes, separating small and large animals in both test splits.

\begin{table*}[!tp]
\supTrain
\end{table*}
\begin{table}[!tb]
\supCategory
\end{table}

\begin{figure*}[!tp]
\supGalleryFigure
\end{figure*}

Point and box coordinates use the upper-left image origin. Masks align to the full frame, and templates are crops of the annotated target. Figure~\ref{fig:supGallery} pairs target appearances with their original language descriptions. In Fig.~\ref{fig:supTraining}, the paired rows are synchronized, making it possible to compare target scale and placement across the two views at the same instant.

\begin{figure*}[!tp]
\supTrainingFigure
\end{figure*}
\begin{figure*}[!tp]
\supTrainingFigureContinued
\end{figure*}

\subsection{Test Set Details}
\label{sec:sup-protocol}
\paragraph{Episode manifest.}
The manifest indexes the 1,024 test episodes by ID, task, map split, and reference length. The episode files contain the reset pose and camera settings. The target trajectory stores one pose per reference tick in $(x,y,z,\psi)$ order. DT stores a separate trajectory for each distractor. Of the DT episodes, 212 have three distractors and 44 have one.

\paragraph{Route groups.}
Table~\ref{tab:supCoverage} lists the map counts and reference lengths by task. Episode counts are balanced across tasks and splits. Seen maps appear in the demonstrations, and unseen maps are held out. The OT analysis groups episodes by the longest annotated reference occlusion, counting both endpoints of each interval. All policies use the same grouping.

\begin{table*}[!tp]
\supCoverage
\end{table*}

Figure~\ref{fig:supRollouts} shows an executed rollout for each task. In the OT example, the target reappears as the UAV advances. Blue curves show the UAV path from each displayed frame onward.

\begin{figure*}[!tp]
\supRolloutFigure
\end{figure*}

\subsection{Evaluation Metrics}
\paragraph{Validity and termination.}
For episode $i$, let $L_i$ be the reference length and $T_i$ the evaluated length. Initialization counts as valid. A subsequent frame has $v_{it}=1$ if the target is visible, the box center lies within the image, and the distance falls within the category's range. The ranges are $[3,12]$\,m for people, robot dogs and small animals, $[5,15]$\,m for motorcycles, and $[10,20]$\,m for cars and large animals. A collision or $100$ consecutive invalid frames can terminate an episode.

\paragraph{Episode rates.}
Let $s_i$ mark route completion with a valid final frame and without collision or target motion error. Let $c_i$ mark any collision. Bars denote episode means, and SR, TR, and CR are reported as percentages. TR retains the full reference length after an early stop.
\begin{equation}
\begin{aligned}
 \mathrm{SR}&=\overline{s_i}, \qquad \mathrm{CR}=\overline{c_i},\\
 \mathrm{TR}&=\overline{\frac{1}{L_i}\sum_{t=1}^{T_i}v_{it}}.
\end{aligned}
\label{eq:sup-rates}
\end{equation}

\paragraph{Relative position error.}
Let $r_{it}$ contain the target's forward and rightward offsets in the UAV yaw frame and the UAV's height above the target. The reference $r_i^\star$ sets the rightward offset to zero and the forward and height offsets to $5$, $7.5$, or $10$\,m for the three groups above. The set $\mathcal P_i$ contains finite position measurements, including those collected on invalid tracking frames.
\begin{equation}
 \mathrm{MRPE}=\overline{\frac{1}{|\mathcal P_i|}
   \sum_{t\in\mathcal P_i}\|r_{it}-r_i^\star\|_2}.
 \label{eq:sup-mrpe}
\end{equation}
MRPE is reported in meters and averages episodes with at least one finite measurement.

\section{EDT Implementation Details}
\label{sec:sup-model}
\subsection{Feature Cache and Training Samples}
We initialize frozen SAM2.1 Hiera Base+ with ground-truth boxes when producing the training cache. The action head draws past entries from the same episode as the current sample. The full configuration uses 1,654,232 training and 186,798 validation samples per epoch. The expert-only configuration uses 827,182 and 93,399. These counts refer to cached samples. Table~\ref{tab:supTrain} reports the underlying recordings.

\subsection{Hyperparameters and Checkpoint Selection}
The action Transformer uses eight attention heads, feed-forward width $1{,}024$, and dropout $0.1$. The shared MLP has two $512$-wide layers. AdamW uses a learning rate and weight decay of $10^{-4}$. We train with 64 samples per worker on 8 workers for 15 epochs. Minimum joint validation loss selects epoch 10 for the full model.

\newpage
\section{Additional Experiments on EDT-Bench}
\label{sec:sup-results}
\subsection{Tracking Across Tasks and Scene Splits}
With matched initial boxes, EDT achieves the highest TR and lowest MRPE in all task--split combinations, and has the highest or tied highest SR (Table~\ref{tab:supScores}). Its advantage over FAn extends across both standard following (STT) and following with distractors (DT). On OT, EDT sustains tracking for more of the route and completes more episodes than OA-VAT (DP) on both splits. OA-VAT (DP) has fewer collisions in these groups, highlighting the role of route completion and tracking coverage in assessing recovery.

GRU is the closest baseline overall. On unseen maps, EDT's tracking-rate gain over GRU is largest on OT, where the policy must handle both unfamiliar layouts and intermittent occlusion.

\begin{table*}[!tp]
\supScores
\end{table*}

\subsection{Perturbed Demonstrations and Auxiliary Supervision}
\paragraph{Perturbed demonstrations.}
Adding perturbed views to expert training improves SR, TR, and MRPE in every task-level and split-level comparison (Tables~\ref{tab:supAblations} and~\ref{tab:supAblationSplits}). The largest success gain is on OT, where the policy often has to regain a usable view. This pattern supports training on viewpoints that require corrections toward the expert trajectory.

\paragraph{Pose and velocity supervision.}
Removing either auxiliary loss increases MRPE across all tasks and both map splits, showing that both losses help the UAV maintain the intended following position. Velocity supervision also improves TR in all tasks, with its largest success gain on OT. The coverage gains show that supervising relative motion also helps sustain tracking along the route.

\begin{table*}[!tp]
\supAblations
\par\medskip
\supAblationSplits
\end{table*}

\subsection{Action History Under Occlusion}
We compare history windows within each group of reference occlusion lengths so that the variants face the same underlying routes. In Table~\ref{tab:supOcclusion}, $H=16$ achieves the highest SR and TR in every group, improving SR by more than 11 percentage points over $H=0$ in each. The gains therefore extend across the tested occlusion lengths.

\begin{table*}[!tp]
\supOcclusion
\par\medskip
\supOutcomes
\end{table*}

The termination counts in Table~\ref{tab:supOutcomes} explain how action history improves OT success. Relative to zero history, the full model reduces collisions, sustained losses, and invalid final views. Reducing both early stops and invalid endings shows that past observations help the policy continue through occlusion and finish with a valid target observation.

Extending the window to $H=32$ increases the available history from 3.2 to 6.4\,s. The TR gap relative to $H=16$ grows with the reference occlusion length, reaching 11.27 percentage points in the longest group. One plausible explanation is that the older memory maps encode target motion and viewing geometry from before the occlusion, which may be less relevant after the target or UAV changes direction. When recent views provide few cues about the target, these older cues can make it harder for the action head to infer how to resume following.

\begin{table*}[!tp]
\supDat
\end{table*}

\newpage
\section{Detailed Experiments of DAT\_Benchmark}
\label{sec:sup-dat}

\subsection{Evaluation Settings and Scoring}
Each map and weather combination uses four bearings separated by $90^\circ$, with ten repetitions per bearing. A simulator-projected box initializes EDT after 25 warm-up decisions. The adapter maps the first $0.2$\,s waypoint to a discrete action using translation and yaw deadbands of $0.02$\,m and $0.3^\circ$.

CR and TSR use separate reward modes. Let $r_{it}^{\mathrm{cont}}$ and $r_{it}^{\mathrm{vis}}$ be their respective rewards, and let $M_i$ be the number of model-controlled decisions. The sum excludes warm-up rewards. TSR uses the full post-warm-up budget of 350 steps.
\begin{equation}
\mathrm{CR}_i=\sum_{t=1}^{M_i}r_{it}^{\mathrm{cont}},\quad
\mathrm{TSR}_i=\frac{1}{350}\sum_{t=1}^{M_i}r_{it}^{\mathrm{vis}}.
\label{eq:sup-dat}
\end{equation}

\subsection{Zero-Shot Evaluation Results}
With one EDT-Bench-trained action checkpoint, EDT's mean TSR exceeds two-thirds in every DAT map--weather pair (Table~\ref{tab:supDat}). EDT exceeds R-VAT's published daytime cross-scene TSR on all maps. Its TSR is also higher at night and in snow and comparable in fog. R-VAT uses DAT training and its original initialization protocol. EDT achieves competitive tracking across scenes and weather without DAT-specific training.

\subsection{Qualitative Tracking Across Weather}
Figure~\ref{fig:supDatTrace} illustrates how the controller updates its flight plan as the road changes direction. In Desert, the blue predictions turn as the vehicle and road rotate in the camera view. At the nighttime Downtown junction, the initialized vehicle remains visible through changes in viewing angle. The Village and Farmland runs show the same following behavior in fog and alongside a snow-covered roadside.

\begin{figure*}[p]
\supDatTraceFigure
\end{figure*}

\end{document}